\documentclass{article}
\usepackage{spconf,amsmath,graphicx,hyperref,booktabs, xcolor, graphicx, makecell, amsfonts, amssymb, pifont, subcaption, multirow}

\title{GeneralMark: Residual-Guided Temporal Representation Learning for Generalized Audio Watermark Attribution}
\name{
Zi Qian Yong$^{1}$,
Hwa Hui Tew$^{1}$,
Shu-Min Leong$^{1}$,
Ajinkya Kulkarni$^{2}$,
Fuad Noman$^{1,}$\sthanks{Corresponding author: Fuad Noman, Fuad.Noman@monash.edu}
}

\address{
$^{1}$School of Information Technology, Monash University Malaysia, Selangor, Malaysia\\
$^{2}$Idiap Research Institute, Martigny, Switzerland
}

\begin{document}
% \ninept
%
\maketitle
\begin{abstract}
Audio watermarking has emerged as an important approach for content provenance, yet existing audio watermarking methods typically rely on method-specific detectors and therefore assume that the watermarking algorithm is known in advance. Identifying the watermarking method itself when this information is unavailable remains largely unexplored.  In this work, we propose GeneralMark, a generalized framework for audio watermark recognition and attribution. GeneralMark jointly exploits waveform representations and watermark-sensitive spectral residuals, together with residual-guided layer selection and gated fusion, to capture discriminative watermark characteristics. Experiments demonstrate strong cross-dataset generalization, achieving 98.41\% accuracy on the unseen LJSpeech dataset, with the full model outperforming all ablated configurations. Furthermore, we extend GeneralMark with continual learning to accommodate newly introduced watermarking methods and evaluate knowledge retention.
These results demonstrate the effectiveness and extensibility of GeneralMark for generalized audio watermark attribution.
\end{abstract}


\section{Introduction}
Recent advances in generative AI have enabled realistic synthetic audio, raising concerns about impersonation, misinformation, and content provenance \cite{li2025survey, huang2025speechfake}. Audio watermarking addresses these concerns by embedding imperceptible signals for authenticity verification and provenance tracking~\cite{ozer2025comprehensive,wen2025sok}. Recent audio watermarking systems, including WavMark \cite{chen2023wavmark}, AudioSeal \cite{roman2024proactive}, Timbre \cite{liu2024timbre}, Perth \cite{resembleai2023perth}, and XAttnMark \cite{liu2025xattnmark} have advanced watermark imperceptibility, robustness, localization, and detection. %However, their detectors or decoders are typically designed for the corresponding watermarking method. In heterogeneous deployment settings, audio may originate from different platforms or generative systems without indicating which watermarking method was used, making it unclear which detector or decoder should be applied for subsequent verification. 
However, their detectors or decoders are typically method-specific, making detector selection challenging in heterogeneous settings where the watermarking method is unknown.
%This motivates a complementary forensic task, which we term \emph{watermark-method attribution}: determining whether an audio sample is watermarked and, if so, which watermarking algorithm produced it.
This motivates watermark-method attribution: determining whether an audio sample is watermarked and identifying the underlying watermarking algorithm.
%determining whether audio is watermarked and, if so, which watermarking algorithm produced it.

Recent studies relevant to watermark-method attribution span three complementary directions: comparative evaluation of audio watermarking algorithms, representation learning for audio forensics, and continual learning for emerging source classes. Comparative benchmarks across multiple watermarking algorithms reveal substantial differences in their robustness and failure patterns \cite{ozer2025comprehensive,wen2025sok, liu2024audiomarkbench, yong2026robustness, yao2026yours, sedaghati2026voxwatermark}, motivating the hypothesis that different embedding mechanisms may leave distinguishable signal traces. In related audio forensics, XLS-R with sensitive layer selection (SLS) exploits information distributed across Transformer layers for deepfake detection \cite{zhang2024audio}, while recent studies investigate self-supervised learning (SSL) representations for deepfake-model attribution \cite{pirlogeanu2026ssl} and combine learned speech features with low-level acoustic cues through gated fusion \cite{khan2026dual}. Continual-learning and source-tracing methods further address the incorporation of newly emerging classes while retaining previously learned knowledge \cite{Castro_2018_ECCV, xiao2025continual}. Yet these directions do not directly address watermark-method attribution or use watermark-derived spectral evidence to guide the selection of pretrained representations. Furthermore, robust watermark-method attribution requires generalization across heterogeneous audio distributions and adaptation to emerging watermarking methods. %Thus, it remains unresolved how to expose method-discriminative watermark traces, use them to guide representation selection, and extend attribution to new watermarking methods.

% We therefore propose GeneralMark, a framework for generalized audio watermark-method attribution. 
% GeneralMark combines multiresolution spectral residuals with all XLS-R Transformer-layer representations, using residual-guided cross-attention for time-varying layer selection followed by gated fusion and hierarchical presence-attribution heads. 
% We further extend GeneralMark with Watermark Knowledge Preserving (WKP) continual learning for incorporating newly introduced watermarking methods. Our contributions are: (1) a formulation and multiclass evaluation protocol for joint watermark presence detection and method attribution; (2) residual-guided XLS-R layer selection with gated cross-representation fusion; and (3) cross-dataset evaluation through systematic ablations, together with a WKP extension for class-incremental watermark-method learning.

To address these gaps, we propose \textbf{GeneralMark}, a framework for generalized audio watermark-method attribution. Our contributions are: (1) a multiclass formulation for joint watermark presence detection and method attribution; (2) residual-guided temporal XLS-R layer selection using multiresolution spectral residuals, followed by gated fusion; and (3) cross-dataset evaluation with systematic ablations, together with a Watermark Knowledge Preservation (WKP) strategy for class-incremental watermark-method learning.

\begin{figure*}[t]
    \centering
    \includegraphics[width=1\linewidth]{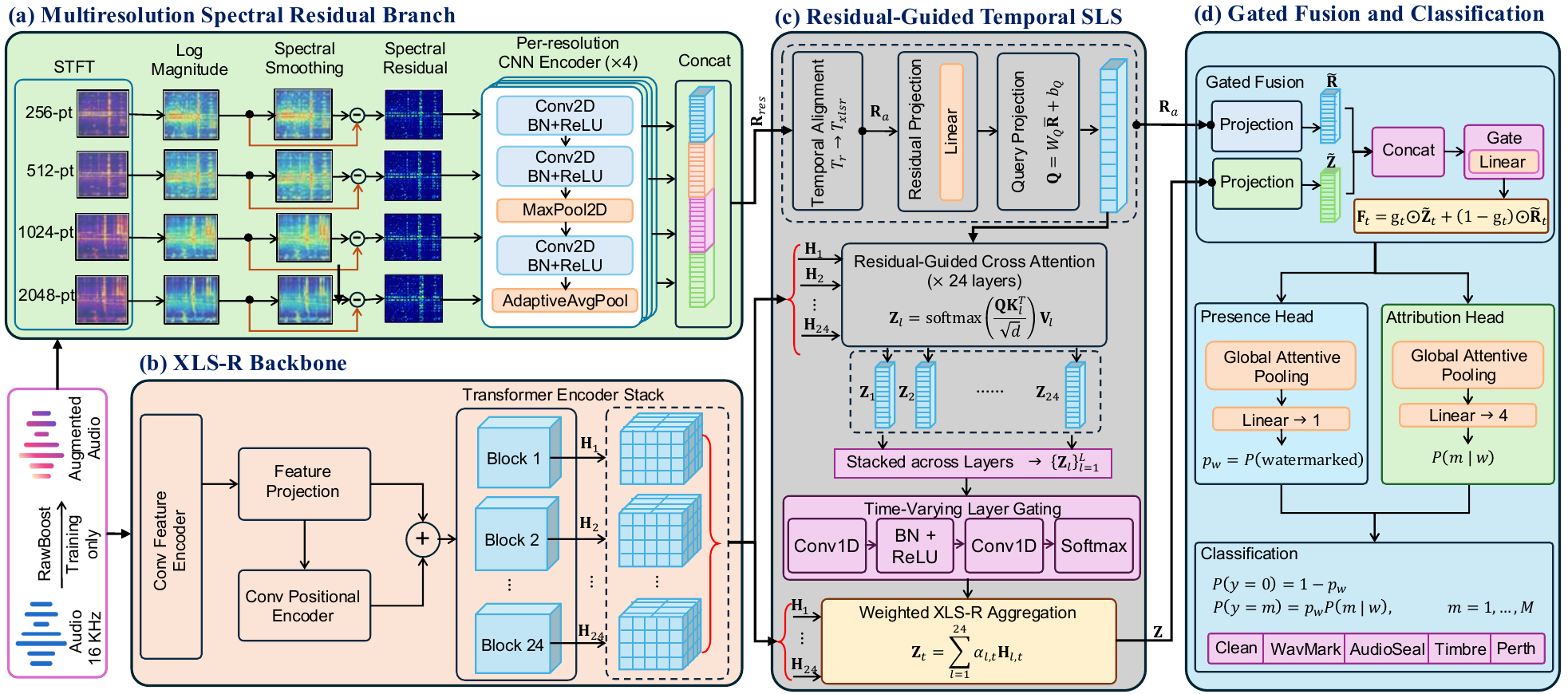}
    \vspace{-5mm}
    \caption{Overview of the proposed GeneralMark framework for joint audio watermark presence and method attribution.}
    \label{architecture}
    \vspace{-3mm}
\end{figure*}

\section{Methodology}

As illustrated in Fig. \ref{architecture}, GeneralMark combines multiresolution spectral residuals with XLS-R representations, uses residual-guided Temporal SLS to derive time-varying layer weights, and performs gated fusion followed by hierarchical watermark-presence and method-attribution prediction.

\subsection{Multiresolution Spectral Residual Branch}
\label{residual_branch}
% Given an input waveform $\mathbf{x}\in\mathbb{R}^{T_{\mathrm{wav}}}$, where $T_{\mathrm{wav}}$ denotes the waveform length in discrete samples, we first transform the signal into multiple time--frequency representations using the Short-Time Fourier Transform (STFT). Using multiple STFT resolutions allows the same waveform to be analysed at different time--frequency granularities, which can reveal complementary watermark-related structure. Specifically, we use FFT sizes $K_i\in\{256,512,1024,2048\}$ with a hop size of 160 samples and a Hann window.  Let $\mathbf{L}^{(i)}$ denote the log-magnitude spectrogram at resolution $i$, and $\mathbf{R}^{(i)}$ its corresponding spectral residual. They are computed as
Given an input waveform $\mathbf{x}\in\mathbb{R}^{T_{\mathrm{wav}}}$, we construct multiresolution time--frequency representations using STFTs with FFT sizes $K_i\in\{256,512,1024,2048\}$, a hop size of 160 samples, and a Hann window. The different resolutions capture complementary time--frequency granularities. Let $\mathbf{L}^{(i)}$ and $\mathbf{R}^{(i)}$ denote the log-magnitude spectrogram and spectral residual at resolution $i$, respectively:
\setlength{\abovedisplayskip}{4pt}
\setlength{\belowdisplayskip}{4pt}
\begin{equation}
    \begin{aligned}
        \mathbf{L}^{(i)}
        &=
        \log\!\left(
        \left|\operatorname{STFT}_{K_i}(\mathbf{x})\right|+\epsilon
        \right),\\
        \mathbf{R}^{(i)}
        &=
        \mathbf{L}^{(i)}
        -
        \operatorname{AvgPool}_{7\times7}
        \!\left(\mathbf{L}^{(i)}\right),
    \end{aligned}
    \label{eq:spectral_residual}
\end{equation}
% where $\epsilon$ is a small constant for numerical stability. The average pooling filter estimates a the local time--frequency background, and its subtraction emphasizes spectro-temporal deviations while attenuating dominant speech structure.
where $\epsilon$ is a small constant for numerical stability. The average pooling estimates the local time--frequency background, so subtraction emphasizes spectro-temporal deviations while attenuating dominant speech structure.
% Each spectral residual $\mathbf{R}^{(i)}$ is processed by an independent CNN encoder $f_i(\cdot)$ to extract compact watermark-sensitive features. Each encoder comprises convolutional blocks with batch normalization and ReLU activation, with pooling along the frequency axis while preserving temporal resolution. This produces a 64-dimensional temporal representation for each STFT resolution. The four outputs are concatenated along the feature dimension to form $\mathbf{R}_{\mathrm{res}} = \operatorname{Concat}_{i=1}^{4} f_i\!\left(\mathbf{R}^{(i)}\right) \in \mathbb{R}^{T_r \times 256}$,
Each $\mathbf{R}^{(i)}$ is processed by a CNN encoder $f_i(\cdot)$ comprising convolution, batch normalization, ReLU, and frequency-axis pooling while preserving temporal resolution. Each encoder produces a 64-dimensional temporal representation, and the four outputs are concatenated as $\mathbf{R}_{\mathrm{res}} =\operatorname{Concat}_{i=1}^{4}f_i(\mathbf{R}^{(i)}) \in\mathbb{R}^{T_r\times256}$, where $T_r$ is the residual-sequence length.
% \begin{equation}
%     \mathbf{R}_{\mathrm{res}}
%     =
%     \operatorname{Concat}_{i=1}^{4}
%     f_i\!\left(\mathbf{R}^{(i)}\right)
%     \in \mathbb{R}^{T_r \times 256},
%     \label{eq:residual_embedding}
% \end{equation}
The resulting temporally resolved representation provides complementary spectral evidence for the subsequent Residual-Guided Temporal SLS and gated fusion modules.

\subsection{XLS-R Backbone}
\label{xlsr_backbone}
In parallel with the spectral-residual branch, the input waveform $\mathbf{x}$ is processed by the pretrained XLS-R 300M backbone \cite{babu2021xls}, consisting of a convolutional feature encoder followed by a stack of Transformer layers. We retain the contextual hidden states $\{\mathbf{H}_l\}_{l=1}^{L}$ from all $L$ Transformer layers rather than using only the final representation, where $\mathbf{H}_l\in\mathbb{R}^{T_{\mathrm{xlsr}}\times D}$ and
$T_{\mathrm{xlsr}}$ denotes the number of temporal frames.For XLS-R 300M, $D=1024$ and $L=24$; all layer representations are passed to Residual-Guided Temporal SLS.

% \begin{table}[t]
% \centering
% \caption{Performance comparison between the XLS-R+SLS baseline and the proposed method.}
% \label{tab:main_results}
% \resizebox{\columnwidth}{!}{%
%     \begin{tabular}{llccccc}
%     \toprule
%     \textbf{Model} &
%     \textbf{Dataset} &
%     \textbf{ACC $\uparrow$} &
%     \textbf{Macro-P $\uparrow$} &
%     \textbf{Macro-R $\uparrow$} &
%     \textbf{Macro-F1 $\uparrow$} &
%     \textbf{AUC $\uparrow$} \\
%     \midrule
%         XLS-R + SLS & LibriSpeech & 96.77 & 0.9685 & 0.9677 & 0.9677 & 0.9980 \\
%         \textbf{GeneralMark} & LibriSpeech & \textbf{98.18} & \textbf{98.20} & \textbf{98.18} & \textbf{98.17} & \textbf{99.91} \\
%         \midrule
%         XLS-R + SLS & LJSpeech & 90.19 & 92.82 & 89.73 & 89.51 & 99.74 \\
%         \textbf{GeneralMark} & LJSpeech & \textbf{98.41} & \textbf{98.41} & \textbf{98.41} & \textbf{98.41} & \textbf{99.94} \\
%         \bottomrule
%     \end{tabular}%
%     }
% \end{table}

\begin{table*}[!ht]
\centering
\caption{Performance comparison between the XLS-R+SLS baseline and the proposed method.}
\vspace{-2mm}
\label{tab:main_results}
\resizebox{\textwidth}{!}{%
    \begin{tabular}{lccccc|ccccc}
        \toprule
        \textbf{Model} &
        \multicolumn{5}{c|}{\textbf{LibriSpeech}} &
        \multicolumn{5}{c}{\textbf{LJSpeech}} \\
        \cmidrule(lr){2-6}
        \cmidrule(lr){7-11}
        &
        \textbf{ACC $\uparrow$} & \textbf{Macro-P} & \textbf{Macro-R $\uparrow$} &\textbf{Macro-F1 $\uparrow$} & \textbf{AUC $\uparrow$} & \textbf{ACC $\uparrow$} & \textbf{Macro-P $\uparrow$} & \textbf{Macro-R $\uparrow$} & \textbf{Macro-F1 $\uparrow$} & \textbf{AUC $\uparrow$} \\
        \midrule
        
        XLS-R + SLS \cite{babu2021xls, zhang2024audio}& 96.77 & 96.85 & 96.77 & 96.77 & 99.80 & 90.19 & 92.82 & 89.73 & 89.51 & 99.74 \\
        \textbf{GeneralMark} & \textbf{98.18} & \textbf{98.20} & \textbf{98.18} & \textbf{98.17} & \textbf{99.91} & \textbf{98.41} & \textbf{98.41} & \textbf{98.41} & \textbf{98.41} & \textbf{99.94} \\

        \bottomrule
    \end{tabular}%
    }
    \vspace{-2mm}
\end{table*}

\noindent
\subsection{Residual-Guided Temporal SLS} \label{2.3}
% In the original SLS~\cite{zhang2024audio}, temporal pooling precedes layer weighting, yielding a single utterance-level weight $\alpha_l$ for each XLS-R layer. We extend SLS by preserving the temporal dimension and predicting time-varying weights $\alpha_{l,t}$, allowing the relative contribution of XLS-R layers to vary across temporal positions. We refer to this extension as \emph{Temporal SLS}. GeneralMark further conditions these temporal layer weights on the spectral-residual representation, yielding the proposed \emph{Residual-Guided Temporal SLS}. 
Original SLS~\cite{zhang2024audio} temporally pools each XLS-R layer representation to predict a single utterance-level weight $\alpha_l$. We retain the temporal dimension to obtain $\alpha_{l,t}$ (Temporal SLS) and condition these weights on spectral-residual evidence, yielding Residual-Guided Temporal SLS.

% The residual sequence $\mathbf{R}_{\mathrm{res}}\in\mathbb{R}^{T_r\times256}$ is first linearly interpolated along time to match the XLS-R sequence length, yielding $\mathbf{R}_{a}\in\mathbb{R}^{T_{\mathrm{xlsr}}\times256}$. It is then projected to the XLS-R feature dimension, $\bar{\mathbf{R}}=\mathbf{R}_{a}W_R+b_R \in\mathbb{R}^{T_{\mathrm{xlsr}}\times D}$. For each XLS-R layer $l$, residual-guided cross-attention uses the projected residual as query and $\mathbf{H}_l$ as keys and values with $\mathbf{Q} = \bar{\mathbf{R}}W_Q+b_Q$, $\mathbf{K}_l = \mathbf{H}_lW_K+b_K$, and $\mathbf{V}_l = \mathbf{H}_lW_V+b_V$,  
% \begin{equation}
% \begin{aligned}
% \mathbf{Q} &= \bar{\mathbf{R}}W_Q+b_Q,\\
% \mathbf{K}_l &= \mathbf{H}_lW_K+b_K,\qquad
% \mathbf{V}_l = \mathbf{H}_lW_V+b_V ,
% \end{aligned}
% \label{eq:qkv}
% \end{equation}
% where $W_Q$, $W_K$, $W_V$, $b_Q$, $b_K$, $b_V$ are the learnable weights and biases, respectively. $\mathbf{Q},\mathbf{K}_l,\mathbf{V}_l \in\mathbb{R}^{T_{\mathrm{xlsr}}\times d}$ and $d=256$.
The residual sequence $\mathbf{R}_{\mathrm{res}}\in\mathbb{R}^{T_r\times256}$ is linearly interpolated to the XLS-R length, yielding $\mathbf{R}_a\in\mathbb{R}^{T_{\mathrm{xlsr}}\times256}$, and projected as $\bar{\mathbf{R}}=\mathbf{R}_aW_R+b_R \in\mathbb{R}^{T_{\mathrm{xlsr}}\times D}$. For layer $l$, we form $\mathbf{Q}=\bar{\mathbf{R}}W_Q+b_Q$, $\mathbf{K}_l=\mathbf{H}_lW_K+b_K$, and $\mathbf{V}_l=\mathbf{H}_lW_V+b_V$, where $\mathbf{Q},\mathbf{K}_l,\mathbf{V}_l \in\mathbb{R}^{T_{\mathrm{xlsr}}\times d}$ and $d=256$. The residual-conditioned representation of layer $l$, $\mathbf{Z}_l\in\mathbb{R}^{T_{\mathrm{xlsr}}\times d}$, is obtained as
\begin{equation}
\mathbf{Z}_l
=
\operatorname{Softmax}\!\left(
\frac{\mathbf{Q}\mathbf{K}_l^{\top}}{\sqrt{d}}
\right)\mathbf{V}_l ,
\label{eq:cross_attn}
\end{equation}
% where the softmax is applied over the key-time dimension and $\mathbf{Z}_l\in\mathbb{R}^{T_{\mathrm{xlsr}}\times d}$ is the residual-conditioned representation of layer $l$.
where the softmax is applied over the key-time dimension.

% The residual-guided representations $\{\mathbf{Z}_l\}_{l=1}^{L}$ are stacked and passed through a lightweight temporal gating network $f_{\mathrm{gate}}(\cdot)$. A softmax over the $L$ layers at each temporal position produces normalized layer weights $\alpha_{l,t}$, such that $\sum_{l=1}^{L}\alpha_{l,t}=1$. The original XLS-R hidden states are then aggregated as
The representations $\{\mathbf{Z}_l\}_{l=1}^{L}$ are stacked and passed through a lightweight temporal gating network $f_{\mathrm{gate}}(\cdot)$, followed by a layer-wise softmax at each temporal position to obtain $\alpha_{l,t}$. The original XLS-R states are then aggregated as
\begin{equation}
\begin{aligned}
\alpha_{l,t}
&=
\operatorname{Softmax}_{l}
\!\left(
f_{\mathrm{gate}}(\{\mathbf{Z}_l\}_{l=1}^{L})
\right)_{l,t},\\
\mathbf{Z}_{t}
&=
\sum_{l=1}^{L}
\alpha_{l,t}\mathbf{H}_{l,t}.
\end{aligned}
\label{eq:temporal_sls}
\end{equation}
% The resulting $\mathbf{Z}\in\mathbb{R}^{T_{\mathrm{xlsr}}\times D}$ therefore preserves the original XLS-R feature space while allowing its layer contribution to vary over time according to spectral-residual evidence.
Thus, $\mathbf{Z}$ preserves the XLS-R feature space with residual-guided, time-varying layer contributions.

\begin{figure}[t]
    \centering
    \includegraphics[width=1\linewidth]{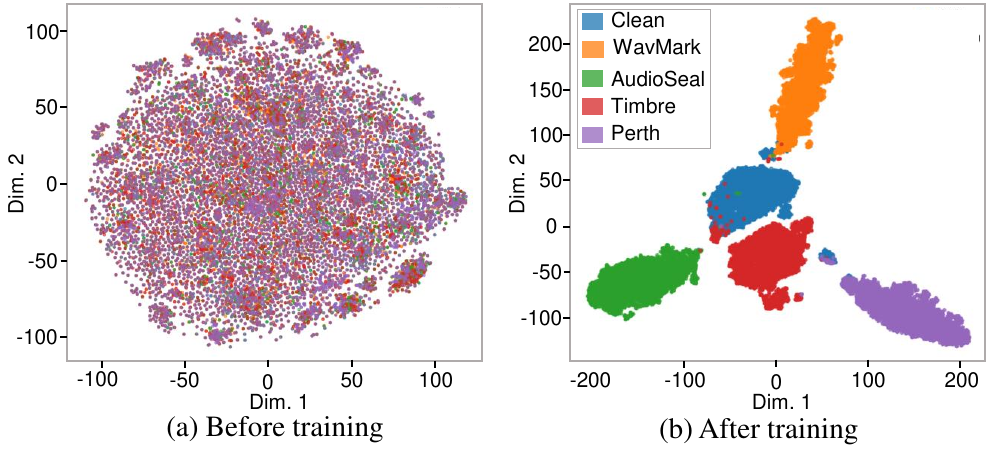}
    \vspace{-4mm}
    \caption{t-SNE visualization of the learned attribution embeddings on LibriSpeech dataset (a) before and (b) after training.}
    \label{fig:comparison}
    \vspace{-4mm}
\end{figure}

\noindent
\subsection{Gated Fusion and Hierarchical Prediction}
\label{sec:fusion}

% The Residual-Guided Temporal SLS representation $\mathbf{Z}\in\mathbb{R}^{T_{\mathrm{xlsr}}\times D}$ and the temporally aligned residual representation $\mathbf{R}_{a}\in\mathbb{R}^{T_{\mathrm{xlsr}}\times256}$ are independently projected into a common $D_f=1024$ dimensional space, yielding $\tilde{\mathbf{Z}}$ and $\tilde{\mathbf{R}}$. A learnable gate is then computed from their concatenation:
The Residual-Guided Temporal SLS representation $\mathbf{Z}$ and aligned residual $\mathbf{R}_a$ are projected into a common $D_f=1024$ dimensional space, yielding $\tilde{\mathbf{Z}}$ and $\tilde{\mathbf{R}}$. A learnable gate is computed from their concatenation:
\begin{equation}
\begin{aligned}
    \mathbf{g}_t &=
    \sigma\!\left(
    \mathbf{W}_g
    [\tilde{\mathbf{Z}}_t;\tilde{\mathbf{R}}_t]
    +\mathbf{b}_g
    \right),\\
    \mathbf{F}_t &=
    \mathbf{g}_t\odot\tilde{\mathbf{Z}}_t+
    (1-\mathbf{g}_t)\odot\tilde{\mathbf{R}}_t ,
    \end{aligned}
    \label{eq:gated_fusion}
\end{equation}
% where $\sigma(\cdot)$ is the sigmoid function and $\odot$ denotes element-wise multiplication. Since $\mathbf{g}_t\in(0,1)^{D_f}$, the fusion is adaptive across both temporal positions and feature dimensions, with larger gate values favoring the XLS-R representation and smaller values favoring the spectral-residual representation.
where $\sigma(\cdot)$ is the sigmoid function and $\odot$ denotes element-wise multiplication. The gate $\mathbf{g}_t\in(0,1)^{D_f}$ provides time- and feature-dependent weighting between the XLS-R and spectral-residual representations.

\noindent\textbf{Hierarchical Task Heads.}
% The fused sequence $\mathbf{F}$ is summarized independently for the two tasks using separate learnable attentive-pooling modules. The presence head estimates the probability $p_w=P(w)$ that the input is watermarked, while the attribution head estimates the conditional distribution $P(m\mid w)$ over the $M$ watermarking methods. The resulting class probabilities are factorized as
The fused sequence $\mathbf{F}$ is processed by separate learnable attentive-pooling heads for watermark presence and method attribution. The presence head estimates $p_w=P(w)$, while the attribution head estimates $P(m\mid w)$ over the $M$ watermarking methods.
\begin{equation}
\begin{aligned}
P(y=0) &= 1-p_w,\\
P(y=m) &= p_w\,P(m\mid w),
\qquad m=1,\ldots,M ,
\end{aligned}
\label{eq:hierarchical_prob}
\end{equation}
% where $y=0$ denotes clean audio and $y=m$ denotes watermark method $m$. This factorization explicitly separates watermark presence from conditional method attribution while producing a normalized $(M+1)$-class distribution.
where $y=0$ denotes clean audio and $y=m$ denotes watermark method $m$, separating watermark presence from conditional method attribution.

\noindent\textbf{Training Objective.}
To jointly optimize watermark-method classification and improve the discriminability of the learned representation, GeneralMark combines cross-entropy (CE) loss with supervised contrastive (SupCon) learning. The CE loss is applied to the hierarchical class distribution defined
above, and the overall objective is
\begin{equation}
\mathcal{L}_{\mathrm{total}}
=
\mathcal{L}_{\mathrm{CE}}
+
\lambda\mathcal{L}_{\mathrm{SupCon}},
\end{equation}
% where $\mathcal{L}_{\mathrm{CE}}$ optimizes the hierarchical watermark presence-and-method attribution objective , while $\mathcal{L}_{\mathrm{SupCon}}$ promotes intra-class compactness and inter-class separation. The coefficient $\lambda$ controls the contribution of the contrastive objective. 
where $\mathcal{L}_{\mathrm{CE}}$ optimizes hierarchical prediction; $\mathcal{L}_{\mathrm{SupCon}}$ promotes intra-class compactness and inter-class separation; and $\lambda$ weights the contrastive term.

\subsection{Watermark Knowledge Preservation (WKP)}
\label{sec:wkp}
% To accommodate newly introduced watermarking methods without retraining the framework from scratch, we extend GeneralMark with a continual learning strategy. Specifically, we consider a class-incremental setting in which new watermarking methods are introduced sequentially while retaining knowledge of previously learned methods. 
To accommodate newly introduced watermarking methods without retraining from scratch, GeneralMark adopts class-incremental continual learning, where new methods are introduced sequentially while retaining previously learned knowledge.
% Inspired by class-incremental learning with knowledge distillation and limited rehearsal~\cite{Castro_2018_ECCV}, at each incremental step, WKP uses the previously trained model as a teacher and a small rehearsal buffer containing samples from earlier classes, while the student learns the expanded set of watermark classes. 
Inspired by class-incremental learning with knowledge distillation and limited rehearsal~\cite{Castro_2018_ECCV}, WKP uses the trained model as a teacher and a rehearsal buffer from earlier classes, while the student learns the expanded class set. The student is optimized using classification and distillation objectives $\mathcal{L}_{\mathrm{WKP}} =(1-\alpha)\mathcal{L}_{\mathrm{CE}} +\alpha T^{2}\mathcal{L}_{\mathrm{KD}}$, where $\mathcal{L}_{\mathrm{CE}}$ optimizes prediction over the expanded class set, $\mathcal{L}_{\mathrm{KD}}$ preserves the teacher's predictions on previously learned classes, $T$ is the distillation temperature, and $\alpha$ weights the distillation term.

% The student is optimized using a combination of classification and knowledge-distillation objectives $\mathcal{L}_{\mathrm{WKP}} = (1-\alpha)\mathcal{L}_{\mathrm{CE}} +  \alpha T^{2}\mathcal{L}_{\mathrm{KD}}$, where $\mathcal{L}_{\mathrm{CE}}$ optimizes prediction over the expanded class set, while knowledge distillation loss, $\mathcal{L}_{\mathrm{KD}}$, encourages the student to preserve the teacher's predictions over previously learned classes. \textcolor{red}{$T$ denotes the distillation temperature}, and $\alpha$ controls the contribution of knowledge distillation.

\begin{table*}[!ht]
\centering
\caption{Ablation study of the proposed framework on the unseen LJSpeech dataset.}
\vspace{-2mm}
\label{tab:ablation}
\resizebox{\textwidth}{!}{%
    \begin{tabular}{lcccccccccc}
        \toprule
        \textbf{Variant} &
        \textbf{XLS-R} &
        \textbf{Residual} &
        \makecell{\textbf{Layer}\\\textbf{Selection}} &
        \textbf{Fusion} &
        \textbf{Classification} &
        \textbf{ACC} & 
        \textbf{Macro-P} & 
        \textbf{Macro-R} &
        \textbf{Macro-F1} &
        \textbf{AUC} \\
        \midrule
        
        XLS-R (\cite{babu2021xls})
        & $\checkmark$
        & \ding{55}
        & \makecell{Original SLS \cite{zhang2024audio}}
        & \ding{55}
        & Direct
        & 90.19
        & 92.82
        & 89.73
        & 89.51
        & 99.74 \\
        
        XLS-R (\cite{babu2021xls})
        & $\checkmark$
        & \ding{55}
        & Temporal SLS 
        & \ding{55}
        & Direct
        & 87.25
        & 89.11
        & 87.29
        & 87.23
        & 99.03 \\
        
        +Residual
        & $\checkmark$
        & $\checkmark$
        & Temporal SLS
        & Concat
        & Direct
        & 92.28
        & 93.22
        & 92.26
        & 92.34
        & 99.58 \\
        
        +Residual Guidance
        & $\checkmark$
        & $\checkmark$
        & Residual Guided
        & Concat
        & Direct
        & 95.95
        & 96.04
        & 95.88
        & 95.91
        & 99.78 \\
        
        +Gated Fusion
        & $\checkmark$
        & $\checkmark$
        & Residual Guided
        & Gated
        & Direct
        & 98.22
        & 98.30
        & 98.15
        & 98.18
        & \textbf{99.94} \\
        
        \textbf{GeneralMark}
        & $\checkmark$
        & $\checkmark$
        & \textbf{Residual Guided}
        & \textbf{Gated}
        & \textbf{Hierarchical}
        & \textbf{98.41}
        & \textbf{98.41}
        & \textbf{98.41}
        & \textbf{98.41}
        & \textbf{99.94} \\
        
        \bottomrule
    \end{tabular}%
    }
    \vspace{-3mm}
\end{table*}

\section{Experiments and Results}

\subsection{Experimental Setup}
\label{sec:experimental_setup}

\noindent\textbf{Datasets and Protocol.}
We train GeneralMark on the \textit{train-clean-100} subset of LibriSpeech~\cite{panayotov2015librispeech}, comprising about 100 hours of English speech from 251 speakers.
We use an 80/20 split, keeping all variants from the same utterance within the same partition. 
%with 20\% held out for validation. 
Each utterance yields one clean sample and four watermarked versions using WavMark, AudioSeal, Timbre, and Perth, forming a five-class watermark-attribution task. We evaluate on the unseen \textit{test-clean} and \textit{test-other} subsets of LibriSpeech, and on unseen LJSpeech~\cite{ljspeech17} for cross-dataset generalization. All audio is resampled to 16~kHz and cropped or zero-padded to 64,600 samples ($\approx4.04$~s).

\noindent\textbf{Training and Evaluation.}
% RawBoost~\cite{tak2022rawboost} is applied only during training for data augmentation. GeneralMark is initialized with the pretrained XLS-R 300M backbone~\cite{babu2021xls}. We train end-to-end with Adam (learning rate \(10^{-5}\), weight decay \(10^{-4}\), batch size 14) for up to 50 epochs. Early stopping with a patience of three is based on validation accuracy. For supervised contrastive learning, we set $\lambda=0.1$ and $\tau=0.1$. Performance is evaluated using accuracy (ACC), macro precision (Macro-P), macro recall (Macro-R), macro F1-score (Macro-F1), and one-vs-rest area under the ROC curve (AUC).
RawBoost~\cite{tak2022rawboost} is applied during training for data augmentation. GeneralMark is initialized with the pretrained XLS-R 300M backbone~\cite{babu2021xls} and trained with Adam (learning rate \(10^{-5}\), weight decay \(10^{-4}\), batch size 14) for up to 50 epochs, with early stopping (patience 3) based on validation accuracy. For supervised contrastive learning, we set $\lambda=0.1$. Performance is evaluated using accuracy (ACC), macro precision (Macro-P), recall (Macro-R), F1-score (Macro-F1), and one-vs-rest AUC.

\begin{table}[!ht]
\centering
\caption{Residual-branch ablation on unseen LJSpeech.}
\label{tab:residual_ablation}
\vspace{-2mm}
\setlength{\tabcolsep}{12pt}
\resizebox{\columnwidth}{!}{%
    \begin{tabular}{lccc}
        \toprule
        \textbf{Representation} &
        \textbf{Resolution} &
        \textbf{Residual} &
        \textbf{ACC} \\
        \midrule
        Log-STFT          & Single (2048) & \ding{55} & 88.80 \\
        Spectral Residual & Single (2048) & \checkmark & 97.89 \\
        Log-STFT          & Multi         & \ding{55} & 88.80 \\
        \textbf{Spectral Residual} & \textbf{Multi} & \checkmark & \textbf{98.41} \\
        \bottomrule
    \end{tabular}%
    }
    \vspace{-0mm}
\end{table}

\begin{table}[!ht]
\centering
\caption{Continual-learning with AWARE and AlignMark.}
\vspace{-2mm}
\label{tab:continual_learning}
\setlength{\tabcolsep}{10pt}
\resizebox{\columnwidth}{!}{%
    \begin{tabular}{lcccc}
        \toprule
        \textbf{New Watermark} &
        \multicolumn{2}{c}{\textbf{LibriSpeech}} &
        \multicolumn{2}{c}{\textbf{LJSpeech}} \\
        \cmidrule(lr){2-3}
        \cmidrule(lr){4-5}
        &
        \textbf{ACC} &
        \textbf{BWT  $\uparrow$} &
        \textbf{ACC} &
        \textbf{BWT  $\uparrow$} \\
        \midrule
    
        AWARE~\cite{pavlovic2026aware}
        & 96.99
        & -1.66
        & 98.89
        & 0.62 \\
    
        AlignMark~\cite{lialignmark}
        & 68.86
        & -15.55
        & 94.66
        & -3.75 \\
    
        AWARE and AlignMark
        & 87.73
        & -14.90
        & 96.27
        & -3.51 \\
    
        \bottomrule
    \end{tabular}%
    }
    \vspace{-4mm}
\end{table}

\noindent\textbf{Comparisons and Ablations.}
% We compare GeneralMark with XLS-R+SLS~\cite{zhang2024audio}, adapted to the same five-class watermark-attribution task and trained under the same protocol. To assess the contribution of each proposed component, we progressively evaluate Temporal SLS, the spectral-residual branch, residual-guided layer selection, gated fusion, and the hierarchical prediction heads. We further ablate the residual branch by comparing Log-STFT and spectral-residual representations under single- and multi-resolution settings.
% We compare GeneralMark with XLS-R+SLS~\cite{zhang2024audio}, adapted to the same five-class watermark-attribution task and training protocol. To assess each proposed component, we progressively evaluate Temporal SLS, the spectral-residual branch, residual-guided layer selection, gated fusion, and hierarchical prediction heads. We further ablate the residual branch by comparing Log-STFT and spectral-residual representations under single- and multi-resolution settings.
We compare GeneralMark with XLS-R+SLS~\cite{zhang2024audio} under the same
five-class task and training protocol. Ablations progressively evaluate
Temporal SLS, spectral residuals, residual guidance, gated fusion, and
hierarchical heads, with single- and multiresolution residual-branch comparisons.

\noindent\textbf{Continual-learning Protocol.}
% For continual learning, we evaluate the addition of AWARE and AlignMark as newly introduced watermarking methods. Knowledge retention is measured using backward transfer (BWT)~\cite{lopez2017gradient}. WKP retains a rehearsal buffer of \textcolor{red}{200 samples from previously learned classes}, with the distillation weight set to $\alpha=0.5$.
For continual learning, we evaluate addition of AWARE and AlignMark watermarks sequentially and measure knowledge retention using backward transfer (BWT)~\cite{lopez2017gradient}. WKP uses a 200-sample rehearsal buffer from each class from prior classes with distillation weight $\alpha=0.5$ and the distillation temperature of $T=2.0$.

% \subsection{Cross-Dataset Attribution}
\subsection{Performance, Ablations, and Continual Learning}

% Table~\ref{tab:main_results} compares GeneralMark with the XLS-R+SLS reference baseline~\cite{babu2021xls, zhang2024audio}, adapted to the same five-class watermark-attribution task. GeneralMark consistently improves performance on both evaluation datasets. On held-out LibriSpeech, it increases ACC from 96.77\% to 98.18\%, while on the unseen LJSpeech dataset the improvement is substantially larger, from 90.19\% to 98.41\%. Similar gains are observed in other metrics, with AUC reaching 99.94 on LJSpeech. The larger improvement on the unseen dataset indicates that the proposed representation is particularly effective for cross-dataset watermark-method attribution. Figure~\ref{fig:comparison} provides a qualitative view of the learned representation: compared with the initial embedding space, the trained model exhibits more compact and better separated watermark-method clusters.
\noindent\textbf{Cross-Dataset Attribution.}
Table~\ref{tab:main_results} compares GeneralMark with the XLS-R+SLS baseline~\cite{babu2021xls,zhang2024audio}, adapted to the same five-class watermark-attribution task. GeneralMark consistently improves performance on both datasets. On held-out LibriSpeech, ACC increases from 96.77\% to 98.18\%, while on unseen LJSpeech, the gain is substantially larger, from 90.19\% to 98.41\%. Similar gains are observed across other metrics, with AUC reaching 99.94\% on LJSpeech. The larger gain on the unseen dataset suggests improved cross-dataset generalization for watermark-method attribution. Figure~\ref{fig:comparison} further illustrates the learned representation: compared with the initial embedding space, the trained model forms more compact and better-separated watermark-method clusters.

% \subsection{Ablation Analysis}
% \label{sec:ablation}

\noindent\textbf{Architecture Ablation.}
% Table~\ref{tab:ablation} evaluates the contribution of the proposed components on the unseen LJSpeech dataset. Replacing the original SLS with Temporal SLS alone reduces ACC from 90.19\% to 87.25\%, indicating that time-varying layer weighting is not sufficient without additional watermark-sensitive evidence. Introducing the spectral-residual branch raises ACC to 92.28\%, while conditioning the temporal layer weights on the residual representation further improves it to 95.95\%. This supports the proposed residual-guided selection strategy over unconditioned Temporal SLS. Replacing feature concatenation with gated fusion yields a further gain to 98.22\%, and the hierarchical prediction heads achieve the best overall performance at 98.41\% ACC and 99.94 AUC. Overall, GeneralMark improves ACC by 8.22 percentage points over the XLS-R+SLS reference baseline on the unseen dataset.
Table~\ref{tab:ablation} evaluates the contribution of each proposed component on the unseen LJSpeech dataset. Replacing the original SLS with Temporal SLS alone reduces ACC from 90.19\% to 87.25\%, indicating that time-varying layer weighting alone is insufficient without additional watermark-sensitive evidence. Introducing the spectral-residual branch raises ACC to 92.28\%, while conditioning the temporal layer weights on the residual representation further improves it to 95.95\%, supporting the proposed residual-guided selection over unconditioned Temporal SLS. Replacing feature concatenation with gated fusion further increases ACC to 98.22\%, while the hierarchical prediction heads yield the best performance at 98.41\% ACC and 99.94\% AUC. Overall, GeneralMark improves ACC by 8.22 percentage points over the XLS-R+SLS baseline.

\noindent\textbf{Residual Representation Ablation.}
Table~\ref{tab:residual_ablation} further examines the design of the spectral-residual branch. With a single STFT resolution, replacing Log-STFT features with spectral residuals increases ACC from 88.80\% to 97.89\%, showing that residual extraction provides substantially more discriminative watermark information than the raw spectral representation. In contrast, using multiple Log-STFT resolutions does not improve over the single-resolution setting, with both obtaining 88.80\% ACC. Applying spectral residual extraction across multiple resolutions achieves the best performance of 98.41\%, indicating that the main gain arises from residual extraction, with multiresolution analysis providing an additional improvement when applied to the
residual representation.

% \subsection{Continual Learning and Knowledge Retention}
% \label{sec:continual_results}

% Table~\ref{tab:continual_learning} evaluates WKP when extending GeneralMark with AWARE and AlignMark. Adding AWARE preserves strong performance, achieving 96.99\% ACC with only $-1.66\%$ BWT on LibriSpeech and 98.89\% ACC with $+0.62\%$ BWT on LJSpeech, indicating little loss of previously learned knowledge. AlignMark is considerably more challenging, particularly on LibriSpeech, where ACC decreases to 68.86\% and BWT reaches $-15.55\%$. The corresponding LJSpeech result remains substantially stronger at 94.66\% ACC and $-3.75\%$ BWT. When both watermarking methods are introduced, GeneralMark achieves 87.73\% and 96.27\% ACC on LibriSpeech and LJSpeech, respectively, although negative BWT remains more pronounced on LibriSpeech. These results show that continual watermark-method attribution is feasible for some newly introduced methods, while knowledge retention remains sensitive to the characteristics of the new watermark and evaluation dataset.
\noindent\textbf{Continual Learning and Knowledge Retention.}
Table ~\ref{tab:continual_learning} evaluates WKP when adding AWARE and AlignMark. AWARE causes little forgetting, with BWT of $-$1.66\% on LibriSpeech and +0.62\% on LJSpeech. The positive BWT suggests that experience replay and shared representations across watermark methods improve performance on learned classes.
%AWARE causes little forgetting, achieving 96.99\% ACC, $-$1.66\% BWT (LibriSpeech) and 98.89\% ACC, +0.62\% BWT (LJSpeech), indicating slight positive backward transfer. 
AlignMark is more challenging on LibriSpeech (68.86\% ACC, $-$15.55\% BWT), compared with LJSpeech (94.66\% ACC, $-$3.75\% BWT). Adding both yields 87.73\% ACC (LibriSpeech) and 96.27\% (LJSpeech), although negative BWT remains more pronounced on LibriSpeech. Overall, continual watermark-method attribution is feasible for some new methods, while knowledge retention remains sensitive to new watermark and evaluation dataset.

\section{Conclusion}
% We introduced GeneralMark, a framework for joint watermark presence detection and watermark-method attribution. Experiments demonstrate strong attribution performance and cross-dataset generalization, while ablation studies validate the contributions of residual-guided layer selection and gated fusion. The proposed WKP strategy further demonstrates the feasibility of extending GeneralMa、rk to newly introduced watermarking methods, although knowledge retention remains dependent on the watermark method and evaluation dataset.
We introduced GeneralMark for joint watermark detection and attribution, showing strong cross-dataset generalization while ablations highlight the benefits of residual-guided layer selection and gated fusion. WKP further supports adaptation to new watermarking methods, although knowledge retention varies across methods and datasets. Future work will improve knowledge retention and support open-set attribution.

\bibliographystyle{IEEEbib}
\bibliography{strings}

\end{document}